\pdfoutput=1
\documentclass[11pt]{article}

\usepackage[T1]{fontenc}
\usepackage[utf8]{inputenc}
\usepackage{lmodern}
\usepackage[a4paper,margin=1in]{geometry}
\usepackage{microtype}
\usepackage{amsmath}
\usepackage{graphicx}
\usepackage{booktabs}
\usepackage{enumitem}
\usepackage[font=small,labelfont=bf]{caption}
\usepackage[round]{natbib}
\usepackage{xcolor}
\usepackage[colorlinks=true,linkcolor=blue!55!black,citecolor=blue!55!black,urlcolor=blue!55!black]{hyperref}

\graphicspath{{./}{figures/}}
\newcommand{\repo}{\url{https://github.com/LotfiDjebbar/Darija-Transformer}}

\title{\Large\textbf{Darija Transformer: A From-Scratch Transformer Encoder\\[3pt] for Algerian Dialect Sentiment Classification}}

\author{%
  Lotfi Djebbar\\[2pt]
  \normalsize Data Science \& Artificial Intelligence\\
  \normalsize École Nationale Polytechnique, Algiers, Algeria\\
  \normalsize \href{mailto:lotfi.djebbar@g.enp.edu.dz}{\texttt{lotfi.djebbar@g.enp.edu.dz}}%
}
\date{}

\begin{document}
\maketitle

\begin{abstract}
\noindent
Algerian Darija is a low-resource language for NLP: it has no standardized orthography and is written with a constant mix of Arabic script, French, and arabizi (Latin-script Arabic with digits standing in for letters), often within a single message. We implement a Transformer encoder entirely from scratch in PyTorch and train it, without any pretraining, for binary sentiment classification of Algerian social-media comments, then place it between two controlled reference points evaluated on the identical split: a TF-IDF linear SVM and a fine-tuned DziriBERT. Before training, we audit candidate corpora quantitatively and reject two commonly used ``Algerian dialect'' datasets, one of which contains no Latin-script text at all. On the retained corpus (11{,}658 comments), the 4.65M-parameter from-scratch model reaches 79.4\% test accuracy (macro-F1 0.794). This is well above the neural baselines published with the corpus, but below a character n-gram TF-IDF SVM trained on the same split (84.5\%) and below DziriBERT (87.4\%, 124M parameters); all pairwise differences are statistically significant. With roughly 9{,}000 labelled examples, self-attention trained from scratch therefore does not match sparse lexical features, and pretraining is what moves beyond them. Finally, a manual re-annotation of a stratified sample of test errors indicates that about a quarter of all apparent errors, and a majority of the errors shared by both neural models, are corpus labelling mistakes rather than model mistakes.
\end{abstract}

\section{Introduction}

Algerian Darija is spoken by tens of millions of people but remains under-resourced in NLP. There is no standardized orthography, and everyday text mixes Arabic script, French, and arabizi within a single sentence, sometimes within a single word. Pretrained language models for Arabic and its dialects \citep{antoun2020arabert,abdulmageed2021arbert}, and DziriBERT for Algerian dialect specifically \citep{abdaoui2021dziribert}, have become the default tool for such text. This paper asks a narrower, more basic question: how far does the Transformer architecture \citep{vaswani2017attention} get \emph{on its own}, trained from random initialization on a small labelled Darija corpus, and where does it stand relative to a simple lexical baseline on one side and a pretrained model on the other?

To answer it, we implement every core component of a Transformer encoder by hand, without \texttt{nn.MultiheadAttention} or \texttt{nn.Transformer}, and evaluate three systems on one fixed train/validation/test split: the from-scratch encoder, a TF-IDF linear SVM, and a fine-tuned DziriBERT. Two methodological steps turned out to matter as much as the model itself. First, datasets labelled ``Algerian dialect'' are not automatically representative of code-switched Darija, so we audit candidate corpora quantitatively before choosing one. Second, test-set labels are not automatically correct \citep{northcutt2021pervasive}, so we manually re-annotate a sample of model errors to separate model mistakes from labelling mistakes.

\paragraph{Contributions.}
\begin{enumerate}[leftmargin=*,itemsep=1pt,topsep=2pt]
  \item A from-scratch Transformer encoder for Darija sentiment classification, with its implementation checks (padding mask, masked pooling, overfitting test) documented and released.
  \item A quantitative audit of three candidate corpora, which changed the data source of the study (Section~\ref{sec:corpus}).
  \item A controlled three-way comparison on an identical split, with confidence intervals and paired significance tests. It yields a negative result for from-scratch training: the 4.65M-parameter Transformer is outperformed by a character n-gram linear SVM, and only the pretrained model exceeds both (Section~\ref{sec:results}).
  \item An error analysis with manual re-annotation that quantifies label noise in the test set (Section~\ref{sec:errors}).
\end{enumerate}

\section{Corpus selection}
\label{sec:corpus}

Three candidate corpora were examined. Two were rejected.

\paragraph{DzSentiA (rejected).} DzSentiA \citep{dzsentia} contains 49{,}864 rows with perfectly balanced binary labels. Its own documentation describes it as covering ``Algerian and modern standard Arabic.'' A content audit agrees: roughly 17\% of rows are hotel reviews, 13\% book reviews, and 2\% movie reviews, and no row contains a single Latin character or digit. A corpus without Latin-script text cannot contain French or arabizi code-switching, the phenomenon this study targets.

\paragraph{Twifil (rejected).} Twifil \citep{moudjari2020algerian} is a Twitter corpus. In the copy available to us (6{,}000 tweets, three sentiment classes), the language field lists 31 languages and only 41\% of tweets are tagged as Arabic; off-topic content unrelated to Algeria was also observed. We judged it too noisy and too small to train on.

\paragraph{Mazari and Djeffal (retained).} The corpus of \citet{mazari2022sentiment} contains 11{,}760 Facebook, YouTube, and Twitter comments. It is binary by construction: each comment was labelled by three annotators with majority agreement, and neutral comments were excluded. We verified its script composition directly: 69.4\% of comments contain Latin characters, 39.5\% contain Arabic script, 8.9\% mix both scripts in the same message, and 13.3\% contain a digit adjacent to a Latin letter, the surface signature of arabizi. Comments are short (17.5 words on average, median 13), consistent with spontaneous social-media text.

\paragraph{Preparation.} Cleaning was deliberately minimal: one corrupted row and 101 duplicates (after whitespace normalization) were removed, and spelling variation, arabizi, and code-switching were left untouched. The resulting 11{,}658 comments (6{,}044 positive, 5{,}614 negative) were split 80/10/10 with stratification into 9{,}326 training, 1{,}166 validation, and 1{,}166 test examples. All systems in this paper use exactly this split.

\section{Method}

\subsection{From-scratch Transformer encoder}

The model is a standard post-layer-normalization encoder \citep{vaswani2017attention,ba2016layernorm} implemented in PyTorch \citep{paszke2019pytorch} from basic tensor operations and linear layers.

\begin{itemize}[leftmargin=*,itemsep=1pt,topsep=2pt]
  \item \textbf{Tokenizer.} A byte-level BPE tokenizer \citep{sennrich2016bpe} with a 12{,}000-token vocabulary, trained on the training split only. Byte-level segmentation needs no word-level preprocessing, which suits Arabic clitics, inconsistent spacing, and arabizi.
  \item \textbf{Embedding and position.} Token embeddings are scaled by the square root of the model dimension and summed with fixed sinusoidal positional encodings.
  \item \textbf{Multi-head self-attention.} Queries, keys, and values are obtained from learned linear projections, split into heads, and combined as
  \[
    \mathrm{Attention}(Q,K,V)=\mathrm{softmax}\!\left(\frac{QK^{\top}}{\sqrt{d_k}}+M\right)V,
  \]
  where $d_k$ is the dimension of one head and $M$ is a padding mask that adds a large negative value to the scores of padding positions before the softmax.
  \item \textbf{Encoder block.} Self-attention and a position-wise feed-forward network (ReLU), each followed by dropout, a residual connection, and layer normalization.
  \item \textbf{Pooling and classifier.} The sentence representation is the mean of the final hidden states over non-padding positions only, followed by a single linear layer. Masking the mean matters: after an encoder block, padding positions are no longer zero vectors, so an unmasked mean would make the prediction depend on the amount of padding.
\end{itemize}

The final configuration uses model dimension 256, 8 attention heads, feed-forward dimension 1{,}024, 2 encoder blocks, dropout 0.1, and a maximum length of 128 tokens (1.8\% of comments are truncated; the mean length is 28.7 tokens). It has 4{,}652{,}034 parameters, of which about 3.1M are token embeddings.

\paragraph{Training.} We use AdamW \citep{loshchilov2019adamw} with a peak learning rate of $10^{-4}$, linear warmup over the first 10\% of steps followed by linear decay, batch size 32, gradient clipping at norm 1.0, at most 20 epochs, and early stopping on validation macro-F1 with patience 3. All random seeds are fixed to 42.

\paragraph{Implementation checks.} Before any full run, the implementation was validated in three ways: attention weights on padding positions are verified to be zero and each attention row to sum to one; masked pooling is verified to be invariant to the content of padding positions; and the full model is trained on 100 examples until it memorizes them (loss from 0.73 to $10^{-4}$, macro-F1 of 1.0 from epoch 17), which rules out shape, masking, and learning-rate errors.

\paragraph{Hyperparameter search.} A first run without weight decay showed training loss decreasing steadily while validation macro-F1 plateaued near 0.77 from epoch 9, which points to a generalization limit rather than an optimization one. We therefore ran a small grid over depth (2 or 4 encoder blocks) and weight decay (0 or 0.01), selecting on validation macro-F1 only (Table~\ref{tab:sweep}).

\subsection{Reference systems}

\paragraph{TF-IDF linear SVM.} As a controlled lexical baseline we train linear support vector machines on TF-IDF features with scikit-learn \citep{pedregosa2011scikit}, in two variants: word unigrams, and character n-grams of length 2 to 5 within word boundaries. Both use sublinear term-frequency scaling and otherwise default hyperparameters; nothing was tuned, so no model selection was performed on either the validation or the test set.

\paragraph{DziriBERT.} DziriBERT \citep{abdaoui2021dziribert} is a BERT-base model \citep{devlin2019bert} pretrained on more than one million Algerian tweets in both Arabic and Latin script. We fine-tune the base checkpoint (\texttt{alger-ia/dziribert}), not its publicly available sentiment variant, which was trained on other data. Fine-tuning uses learning rate $2\times10^{-5}$, batch size 16, mixed precision, and early stopping on validation macro-F1 with patience 2; the best epoch was the second.

\paragraph{Published baselines.} \citet{mazari2022sentiment} report accuracies of 68.07\% (SVM), 62.96\% (CNN), and 62.11\% (RNN) on the unnormalized corpus, and up to 84.21\% (multinomial naive Bayes) after transliterating arabizi into Arabic script. These figures come from the authors' own features, protocol, and data partition. We quote them for context only; they are not a controlled comparison.

\subsection{Evaluation}

We report accuracy and macro-averaged F1 on the 1{,}166-example test set, with 95\% Wilson score intervals \citep{wilson1927probable} for accuracy. Because all systems are evaluated on the same examples, pairwise differences are tested with the exact McNemar test \citep{mcnemar1947note} on discordant predictions.

\section{Results}
\label{sec:results}

\begin{table}[t]
\centering
\small
\caption{Hyperparameter grid for the from-scratch model. Selection used validation macro-F1 only.}
\label{tab:sweep}
\begin{tabular}{ccrc}
\toprule
Encoder blocks & Weight decay & Parameters & Validation macro-F1 \\
\midrule
\textbf{2} & \textbf{0.01} & \textbf{4.65M} & \textbf{0.7999} \\
4 & 0.01 & 6.23M & 0.7916 \\
2 & 0    & 4.65M & 0.7715 \\
4 & 0    & 6.23M & 0.7228 \\
\bottomrule
\end{tabular}
\end{table}

\paragraph{Hyperparameter search.} Weight decay improved validation macro-F1 at both depths, and on validation the 2-block model was ahead of the 4-block one (Table~\ref{tab:sweep}). Without weight decay the 4-block model stopped early at epoch 6. The selected configuration (2 blocks, weight decay 0.01) reaches 79.42\% test accuracy. The initial configuration (2 blocks, no weight decay), which had been evaluated on the test set before the search, reaches 79.33\%: the two differ by a single test example. The 2.8-point validation gain attributed to weight decay therefore did not transfer to the test set, a point we return to in Section~\ref{sec:discussion}.

\begin{table}[t]
\centering
\small
\caption{Test-set results on the identical split (1{,}166 examples). Brackets give 95\% Wilson intervals. Training time is wall-clock time in our runs and is indicative only. The last three rows are quoted from \citet{mazari2022sentiment}; they were obtained under a different protocol and are not directly comparable.}
\label{tab:main}
\begin{tabular}{lrrlc}
\toprule
Model & Parameters & Training time & Accuracy (\%) & Macro-F1 \\
\midrule
From-scratch Transformer (ours) & 4.65M & $\sim$2 min & 79.42 \;[77.0, 81.6] & 0.7940 \\
Word TF-IDF + linear SVM & 38.8K & seconds & 81.82 \;[79.5, 83.9] & 0.8181 \\
Char.\ n-gram TF-IDF + linear SVM & 208K & seconds & 84.48 \;[82.3, 86.4] & 0.8446 \\
DziriBERT, fine-tuned & 124.4M & $\sim$12.5 min & \textbf{87.39} \;[85.4, 89.2] & \textbf{0.8736} \\
\midrule
\multicolumn{5}{l}{\emph{Published with the corpus (different protocol)}} \\
SVM & -- & -- & 68.07 & -- \\
CNN & -- & -- & 62.96 & -- \\
RNN & -- & -- & 62.11 & -- \\
\bottomrule
\end{tabular}
\end{table}

\paragraph{Main comparison.} Table~\ref{tab:main} gives the test results. The from-scratch Transformer exceeds the CNN and RNN accuracies published with the corpus by 16 to 17 points, though under a different protocol. Under controlled conditions the picture is different: a character n-gram linear SVM with default settings, trained in a few seconds on a CPU, is 5.1 points more accurate than the Transformer, and the word-level SVM is 2.4 points more accurate. Fine-tuned DziriBERT is the best system, 8.0 points above the from-scratch model and 2.9 points above the character SVM.

The ordering is statistically reliable. Using the exact McNemar test, DziriBERT is correct on 157 test examples that the from-scratch model gets wrong, against 64 in the other direction ($p<10^{-9}$). The character SVM against the from-scratch model gives 134 against 75 ($p<10^{-4}$), and DziriBERT against the character SVM gives 92 against 58 ($p=0.007$). The from-scratch model's errors are balanced across classes: 116 of 562 negative and 124 of 604 positive test examples are misclassified.

\subsection{Error analysis and label noise}
\label{sec:errors}

We compared the predictions of the from-scratch model and DziriBERT example by example. This analysis, including the manual annotation below, was carried out on the initial from-scratch configuration (no weight decay, 79.33\% test accuracy), before the hyperparameter search. That checkpoint has the same architecture as the final one and one more test error, but the two disagree on 51 of the 1{,}166 test predictions, so the counts in this section describe the initial checkpoint. For reference, the corresponding counts for the final checkpoint are given at the end of the section.

Of the 1{,}166 test examples, 859 (73.7\%) are classified correctly by both models, 160 are misclassified only by the from-scratch model, 66 only by DziriBERT, and 81 by both, for 307 examples with at least one error. Simple surface heuristics explain little: only 22 of the 307 mix Arabic and Latin script, and only 18 contain a recognized negation marker.

From each of the three error categories we sampled 30 examples at random (90 in total). For each, the sentiment was judged from the text by a single annotator (the author) and compared with the corpus label; a disagreement is counted as a likely annotation error (Table~\ref{tab:errors}).

\begin{table}[t]
\centering
\small
\caption{Manual re-annotation of sampled test errors (30 per category). ``Likely annotation error'' means the annotator's judgement contradicts the corpus label. Brackets give 95\% Wilson intervals. The weighted row scales each category's rate by its size.}
\label{tab:errors}
\begin{tabular}{lrrl}
\toprule
Error category & Errors & Sampled & Likely annotation error \\
\midrule
Both models wrong            & 81  & 30 & 19 \;(63.3\%) \;[46, 78] \\
Only DziriBERT wrong         & 66  & 30 & \phantom{0}7 \;(23.3\%) \;[12, 41] \\
Only from-scratch wrong      & 160 & 30 & \phantom{0}2 \;(\phantom{0}6.7\%) \;[2, 21] \\
\midrule
All sampled (unweighted)     & 307 & 90 & 28 \;(31.1\%) \\
All errors (weighted estimate) & 307 & -- & $\approx$77 \;(25.2\%) \\
\bottomrule
\end{tabular}
\end{table}

Because the three categories have different sizes but equal sample sizes, the pooled sample rate (31.1\%) over-represents the smallest categories. Weighting each category's rate by its size gives an estimated 77 annotation errors among the 307 error cases, or 25.2\%. Three observations follow.

First, when both models disagree with the corpus label, the label is more often wrong than the models: an estimated 63\% of the ``both wrong'' cases are annotation errors. Shared errors are thus a poor proxy for intrinsically hard examples in this corpus. Second, the examples that only the from-scratch model gets wrong are almost all genuine mistakes (28 of 30), so the gap between the two neural models is real and not a labelling artifact. Third, label noise bounds the measurable accuracy. The estimated 77 mislabelled examples are 6.6\% of the test set, and this is a lower bound on the test label-noise rate, since examples that both models classify ``correctly'' were not inspected. By the same weighting, about 45\% of DziriBERT's 147 errors and about 26\% of the from-scratch model's 241 errors are attributable to labels rather than to the model.

\paragraph{Final checkpoint.} For the selected from-scratch configuration the category counts are 862 correct by both, 157 wrong only for the from-scratch model, 64 wrong only for DziriBERT, and 83 wrong for both (304 examples with at least one error). The manual sample was not redrawn for this checkpoint.

\subsection{Qualitative analysis}

\begin{figure}[t]
\centering
\includegraphics[width=\linewidth]{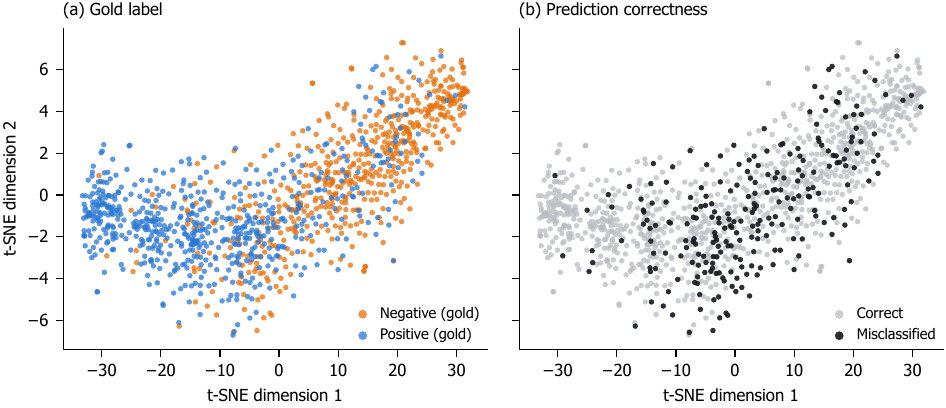}
\caption{t-SNE projection of the pooled sentence representations of the from-scratch model for all 1{,}166 test examples. (a) Colored by corpus label. (b) The same points colored by whether the prediction is correct.}
\label{fig:tsne}
\end{figure}

\paragraph{Sentence representations.} Figure~\ref{fig:tsne} shows a t-SNE projection \citep{vandermaaten2008tsne} of the pooled sentence vectors on the test set. The two classes occupy opposite ends of a single continuous band, with a broad region in the middle where they overlap, rather than forming two separated clusters. Misclassified examples are visibly denser in that middle region and sparse at the two ends. As with any t-SNE plot, distances are only locally meaningful and the picture is illustrative.

\begin{figure}[t]
\centering
\includegraphics[width=\linewidth]{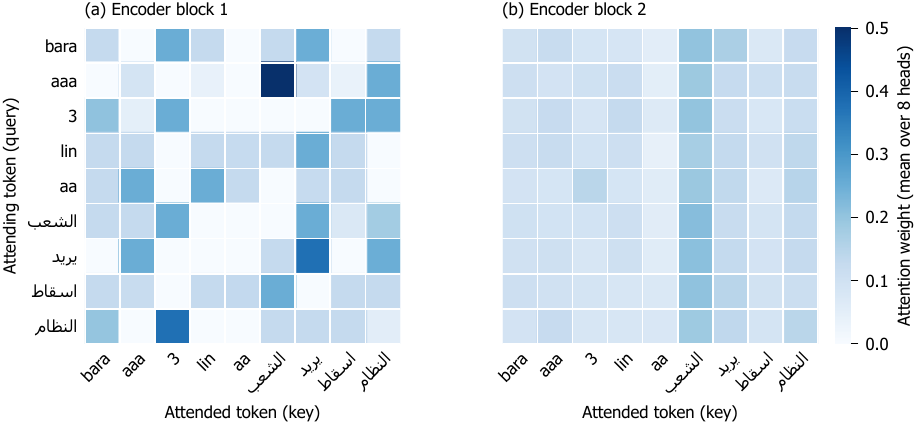}
\caption{Attention weights of the from-scratch model, averaged over the 8 heads, for the code-switched test comment ``baraaaa 3linaa \emph{al-sha\textsuperscript{c}b yur\=\i d isq\=a\d{t} al-ni\d{z}\=am}'' (``get away from us; the people want the fall of the regime''), which the model correctly classifies as negative. Axis labels are the model's BPE tokens. (a) First encoder block. (b) Second encoder block.}
\label{fig:attn}
\end{figure}

\paragraph{Attention.} Figure~\ref{fig:attn} shows head-averaged attention for a test comment that joins an arabizi fragment to a slogan in Arabic script. The two blocks behave very differently. In the first block each head is close to one-hot (on this example the largest weight in an attention row averages 0.97), so the head average takes values near multiples of one eighth and each cell roughly counts the heads that select that token. Several of these selections cross the script boundary: four of the eight heads at the Latin token ``aaa'' select the Arabic word \emph{al-sha\textsuperscript{c}b} (``the people''). In the second block attention is diffuse (largest weight 0.34 on average), and every position gives its largest share, between 0.17 and 0.22 against a uniform value of 0.11, to that same word. A single example cannot establish what the model has learned, and attention weights are not by themselves an explanation of a prediction \citep{jain2019attention}; we include the figure as a description of the mechanism, not as evidence of linguistic structure.

\section{Discussion}
\label{sec:discussion}

\paragraph{What from-scratch training buys.} The from-scratch Transformer learns the task to a useful degree, but with about 9{,}000 labelled comments it does not match a linear classifier over character n-grams. This is consistent with the nature of the data. Orthographic variation in Darija is extreme, and overlapping character n-grams give a linear model direct, robust access to sub-word evidence shared between spelling variants, while a randomly initialized encoder must learn every token embedding from the same few thousand examples. Sentiment in short comments is also largely lexical, which limits what contextual modelling can add at this scale. The published neural baselines on this corpus are far lower than all three of our systems, which suggests that protocol and features, more than model family, drive the differences between studies; it is also why we treat only the same-split results as evidence.

\paragraph{What pretraining buys.} DziriBERT is the only system that clearly improves on the lexical baseline. The two Transformers share an architecture family and differ in scale (124.4M against 4.65M parameters) and, above all, in exposure to more than a million unlabelled Algerian tweets. Our experiments do not separate these two factors. Pretraining the small architecture on unlabelled Darija, for instance the 466{,}000 unlabelled comments released with the source corpus, would be the direct test.

\paragraph{Validation gains at this sample size.} The grid search selected weight decay on a 2.8-point validation improvement that amounted to one test example. A 95\% interval on a 1{,}166-example split spans about $\pm 2.3$ points, and we used a single random seed, so differences of this size between configurations of the same model should not be interpreted. The comparisons between systems in Table~\ref{tab:main} are larger and are supported by paired tests.

\paragraph{Label noise.} An estimated quarter of the observed errors are labelling mistakes, and the proportion is highest precisely where models agree with each other against the label. As accuracy on this corpus rises, an increasing fraction of the remaining ``errors'' will be noise, and small differences between strong systems will become uninterpretable without a cleaned test set.

\section{Limitations}

All neural results come from a single random seed, so variance across initializations is not measured. The corpus is binary by construction and has no neutral class. The hyperparameter grid for the from-scratch model is small (four configurations), and the SVM baselines were not tuned at all, so neither is an upper bound for its family. The manual re-annotation covers 90 of 307 error cases, was performed by a single annotator who is not independent of the study, and was drawn from the initial rather than the final from-scratch checkpoint; its percentages are estimates with wide intervals (Table~\ref{tab:errors}), and examples that both models classify correctly were not examined. DziriBERT predictions use the same 128-token limit as the from-scratch model. Finally, results are reported for one corpus and may not transfer to other sources of Darija text.

\section{Conclusion}

We built a Transformer encoder from scratch and trained it without pretraining on a verified code-switched Algerian Darija sentiment corpus. It reaches 79.4\% test accuracy, which is respectable for 4.65M parameters and roughly 9{,}000 training examples but below a character n-gram linear SVM (84.5\%) and a fine-tuned DziriBERT (87.4\%) on the same split. For low-resource dialectal text at this scale, a strong lexical baseline is therefore the reference that a neural model must beat, and pretraining on in-dialect text is what achieves it. Two methodological results stand independently of the model: corpora labelled as Algerian dialect differ sharply in whether they contain code-switching at all, and about a quarter of the apparent test errors on the retained corpus are labelling mistakes. Future work includes pretraining the small encoder on unlabelled Darija, repeating the comparison across several seeds, and releasing a re-annotated test set.

\paragraph{Code and data availability.} Code, data-processing scripts, the fixed split, the error-analysis files with manual annotations, and the full experiment log are available at \repo.

\bibliographystyle{plainnat}
\bibliography{references}

\end{document}